%% file: paper_similarity.tex
\documentclass[a4paper,oneside,11pt]{article}

\input{preamble/packages.tex}

\input{preamble/commands.tex}

\input{preamble/abbreviations.tex}

\graphicspath{
    {figures/}
}

\title{On the Similarity of Occupations}

\author[1]{Alexander M. Esser\,\orcidlink{0000-0002-5974-2637}}
\author[1]{Thomas Reiser\,\orcidlink{0009-0007-5452-7800}}
\author[1,2]{Jan Jürjens\,\orcidlink{0000-0002-8938-0470}}
\author[1,3,4]{Jens Dörpinghaus\,\orcidlink{0000-0003-0245-7752}}

\affil[1]{Department of Computer Science, University of Koblenz, Germany}
\affil[2]{Fraunhofer Institute for Software and Systems Engineering (ISST), Dortmund, Germany}
\affil[3]{Federal Institute for Vocational Education and Training (BIBB), Bonn, Germany}
\affil[4]{Linnaeus University (LNU), Växjö, Sweden}

\affil[ ]{\texttt{alexanderesser@uni-koblenz.de}}

\date{}

\begin{document}

\begingroup
\makeatletter
\renewcommand{\thefootnote}{}
\renewcommand{\@makefntext}[1]{%
    \noindent #1%
}
\maketitle
\footnotetext{Full version of the abstract submitted to the
    \emph{Researching Work \& Learning International Conference 2026}.}
\makeatother
\endgroup

\input{parts/abstract}

\input{parts/keywords}

\pagebreak

\input{parts/introduction}
\input{parts/introduction/taxonomies}

\input{parts/introduction/contributions}
\input{parts/introduction/outline}

\input{parts/related_work}

\input{parts/method}
\input{parts/method/similarity_measures}

\input{parts/implementation}

\input{parts/evaluation}
\input{parts/evaluation/taxonomies}
\input{parts/evaluation/embeddings}
\input{parts/evaluation/gender}

\input{parts/conclusion}
\input{parts/conclusion/future_work}

\bigskip

{\footnotesize During the preparation of this study, the authors used ChatGPT, Claude, DeepL, and GitHub Copilot for spelling and grammar checks and for wording suggestions. The authors have reviewed and edited the output and take full responsibility for the content of this publication.}

\pagebreak

\bibliographystyle{apalike}
\bibliography{references}

\pagebreak

\appendix
\section{Appendix}
\input{parts/method/mathematical_foundations}

\end{document}

%% file: preamble/packages.tex
\usepackage[american]{babel}
\usepackage[autostyle]{csquotes}

\usepackage{caption}
\usepackage{subcaption}
\usepackage{calc}

\usepackage{amssymb}
\usepackage{amstext}
\usepackage{amsmath}
\usepackage{amsthm}

\usepackage{listings} 
\usepackage[bottom]{footmisc}
\usepackage{setspace}
\usepackage{csvsimple}
\usepackage{authblk}
\usepackage{xspace}

\usepackage{parskip}

\usepackage{natbib}

\usepackage{xcolor}

\usepackage[acronym, nomain, section]{glossaries}
\setacronymstyle{long-short}

\usepackage{tabularx}
\usepackage{booktabs}
\usepackage{microtype}
\usepackage{titlesec}
\titlespacing*{\paragraph}
{0pt}   
{6pt}   
{1em}   
\usepackage{needspace}

\usepackage[hidelinks]{hyperref}
\usepackage{cleveref}
\usepackage{orcidlink}

%% file: preamble/commands.tex
\newcommand{\cfcite}[1]{\citep[cf.][]{#1}}

\newcommand{\eg}{e.\,g.\@\xspace}
\newcommand{\ie}{i.\,e.\@\xspace}

\newcommand{\ordinal}[2]{#1\textsuperscript{#2}}

\providecommand{\keywords}[1]{%
    \vspace{0.5em}
    {\footnotesize
    \noindent\textbf{Keywords: } #1
    }
}

\newcommand{\edit}{\text{edit}}
\newcommand{\lex}{\text{lex}}
\newcommand{\sem}{\text{sem}}
\newcommand{\simi}{\text{sim}} 

\newcommand{\vect}[1]{\vec #1}

\definecolor{pykeyword}{RGB}{0,0,120}
\definecolor{pystring}{RGB}{150,0,0}
\definecolor{pycomment}{RGB}{0,110,0}

\lstdefinestyle{python}{
    language=Python,
    basicstyle=\ttfamily\small,
    keywordstyle=\color{pykeyword}\bfseries,
    stringstyle=\color{pystring},
    commentstyle=\color{pycomment}\itshape,
    showstringspaces=false,
    breaklines=true,
    columns=fullflexible,
    keepspaces=true,
    tabsize=2,
    frame=none,
    xleftmargin=0pt,
    xrightmargin=0pt,
    aboveskip=1em,
    belowskip=1em,
    captionpos=b
}

%% file: preamble/abbreviations.tex
\newacronym{CRF}{CRF}{Conditional Random Field}
\newacronym{CVET}{CVET}{Continuing Vocational Education and Training}

\newacronym{DAPT}{DAPT}{Domain-adaptive Pre-training}

\newacronym{DNN}{DNN}{Deep Neural Network}

\newacronym{HMM}{HMM}{Hidden Markov Model}

\newacronym{IE}{IE}{Information Extraction}
\newacronym{ILO}{ILO}{International Labour Organization}

\newacronym{LLM}{LLM}{Large Language Model}
\newacronym{LSTM}{LSTM}{Long Short-Term Memory}

\newacronym{NAT}{NAT}{Noise-aware Training}
\newacronym{NER}{NER}{Named Entity Recognition}
\newacronym{NLP}{NLP}{Natural Language Processing}

\newacronym{OCR}{OCR}{Optical Character Recognition}

\newacronym{PCA}{PCA}{Principal Component Analysis}

\newacronym{STS}{STS}{Semantic Textual Similarity}

\newacronym{VET}{VET}{Vocational Education and Training}
\newacronym{VLM}{VLM}{Vision Language Model}

%% file: parts/abstract.tex


\begin{abstract}
    \noindent\textbf{Introduction}\\
    How can we measure the similarity of two occupations? This question is relevant for a wide range of applications in vocational education and training (VET) and labor-market research. Methods for the automatic classification of job titles, the extraction of occupations from textual documents, or the analysis of vocational terminology all require a similarity metric in the background; they must be able to robustly determine whether two occupational expressions refer to closely related occupations or not.

    From a workplace learning perspective, occupations are not only labels in a taxonomy. They represent bundles of tasks, competencies, and work practices. Particularly in times of crisis, technological change, and occupational transformation, workers, training providers, and VET institutions need to identify how occupations change and in which emerging areas reskilling may be required.

    \medskip\noindent\textbf{Proposed Method}\\
    In this paper, we propose an approach for measuring the similarity of occupations, taking into account two complementary types of similarity: lexical and semantic similarity.
    Lexical similarity captures how similar two occupational titles are with respect to their string representations. It is useful for handling spelling variants, typographical errors, and minor differences. For example, \enquote{electrician} and \enquote{electricain} (including a typo) have a high lexical similarity, as they differ only by one swapped letter. However, lexical similarity alone is insufficient for many occupational use cases, since different expressions may refer to the same or to highly similar occupations while being lexically different, for instance, \enquote{software developer} and \enquote{programmer}.

    To address this limitation, we combine lexical and semantic similarity. While lexical similarity can be computed directly from the string representations of two occupations, semantic similarity is calculated on the basis of vector representations. Occupational titles are embedded into a numerical vector space such that semantic similarity is preserved. Occupations with similar meaning should remain close to each other within the vector space. In this way, our approach applies techniques from information retrieval and natural language processing (NLP) to the labor-market domain and provides a basis for comparing occupations beyond surface-level string matching.

    This work is part of a broader research agenda on automatic information extraction from VET documents. Previous work has focused on detecting entities such as job titles, skills, working activities, and equipment in continuous text. However, searching only for explicit occupational titles remains error-prone, especially when titles contain spelling errors, occur in variant forms, or are described implicitly. Our long-term goal is to infer occupations from their semantic context, for example from the skills, tasks, and working activities mentioned in a vocational document. Measuring the similarity between occupations is an important step towards this goal.

    \medskip\noindent\textbf{Findings}\\
    The evaluation examines the proposed similarity measures from different perspectives. We evaluate whether the computed similarity values reflect relations represented in standard taxonomies. Furthermore, we quantitatively compare lexical and semantic similarity to analyze which aspects of occupations are captured by each measure. Finally, we compare different embedding approaches to examine how the choice affects semantic similarity values.

    The contributions of this paper are: First, we propose a concept for measuring the similarity of occupations that combines lexical and semantic similarity. Second, we introduce a semantic-aware embedding approach for occupations, thereby applying NLP methods to VET and labor-market data. Third, we provide an implementation and evaluate the approach on VET taxonomy data in order to assess whether the computed similarities reflect relations represented in standard taxonomies.
    To demonstrate the approach in practice, we also provide an online demo:
    \begin{center}
        \url{https://uni-ko.de/similarity-occupations}.
    \end{center}

    Overall, our approach supports future work on the automatic extraction, classification, and semantic interpretation of occupations in VET and labor-market data.
\end{abstract}

%% file: parts/keywords.tex

\enlargethispage{\baselineskip}
\needspace{2\baselineskip}

\keywords{
    occupational similarity;
    semantic similarity;
    lexical similarity;
    occupation embeddings;
    vocational education and training;
    labor-market data;
    natural language processing;
    information extraction
}

%% file: parts/introduction.tex

\section{Introduction}
\label{sec:introduction}

Is a \enquote{software developer} the same as a \enquote{programmer}? And is a \enquote{medical doctor} the same as a \enquote{physician}?

For textual data, two fundamentally different types of similarity exist: lexical similarity and semantic similarity.
\emph{Lexical similarity} measures how similar two strings are with respect to their characters, while \emph{semantic similarity} measures how close they are with regard to their meaning.

Lexical similarity is particularly useful for handling spelling variations and typographical errors.
For example, \enquote{electrician} and \enquote{electricain} (including a typo) have a high lexical similarity, as they differ only by one swapped letter.
However, lexical similarity alone is insufficient because different expressions may describe the same occupation.
Semantic similarity addresses this by measuring meaning rather than spelling.
For instance, \enquote{software developer} and \enquote{programmer} are semantically very close ($\simi_{\sem} = $ 63.0\,\%), despite being lexically different ($\simi_{\lex} = $ 17.7\,\%).
The same holds for pairs such as \enquote{physician} and \enquote{medical doctor}, \enquote{car mechanic} and \enquote{automotive technician}, or \enquote{teacher} and \enquote{professor}.

\citet{Kostadinovska2026} argues that classical string-matching approaches are insufficient in many VET use cases, as they account neither for synonymy nor for contextual meaning. Such approaches consider only lexical similarity, not semantic similarity.
Therefore, both types of similarity should be taken into account.

Lexical similarity can be computed, \eg, using the Edit Distance \citep{Levenshtein1966}, while semantic similarity is more complex to estimate.
Occupational titles, \ie, textual strings, are typically embedded into a numerical vector space.
The goal is to preserve the semantic similarity when embedding the occupations as vectors.
We therefore propose a semantic-aware embedding approach for occupations.
Different state-of-the-art word embedding approaches are compared.

\begin{figure}[pt]
    \centering
    \includegraphics[width=0.9\textwidth]{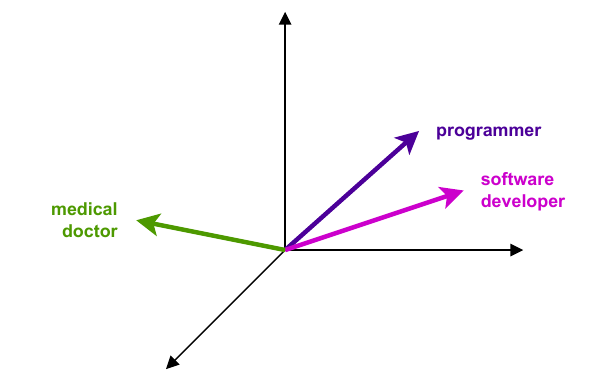}
    \caption{Occupations embedded as vectors.}
    \label{fig:example}
    \vspace{0.5em plus 1em}
\end{figure}

\Cref{fig:example} illustrates how occupations are represented as vectors in an embedding space.
The occupations \enquote{software developer} and \enquote{programmer} lie close to each other, while \enquote{medical doctor} points in a very different direction.
Here, the direction of the vectors matters rather than their magnitude: Vectors pointing in similar directions correspond to semantically similar occupations.

\citet{Dorau2025b} emphasize that the automated classification of job titles is an important topic in both academic research and practical labor market analysis.
Measuring the similarity of occupations is closely related to occupational classification.
\citet{Schierholz2014} and \citet{Schierholz2021} point out that identifying a single \enquote{correct} occupation is not always possible. Even humans might disagree about which occupational term is most appropriate.

From a workplace learning perspective, occupations are not only labels in a taxonomy. They represent bundles of tasks, competencies, and work practices. Research on workplace learning emphasizes that learning is closely linked to participation in work and competence development \cfcite{LaveWenger1991, Billett2001, Eraut2004, Tynjala2008}. Measuring occupational similarity can support VET research by making visible how different occupations overlap in terms of terminology, expected competencies, and possible learning paths.
Particularly in times of crisis, technological change, and occupational transformation, workers, training providers, and VET institutions need to identify how occupations change and in which emerging areas reskilling may be required.

This work is part of our long-term research agenda on automatic information extraction from \gls{VET} documents.
The term \gls{VET} here is intended to also include \gls{CVET}, covering advanced and upgrading training.
In prior studies \citep{Esser2026, Esser2026a, Esser2026b}, we developed domain-adapted \gls{NER} models to detect different types of entities in continuous text, including job titles, skills, working activities, and equipment.
Nevertheless, searching for explicit occupational titles remains error-prone, especially when spelling errors occur or occupations are only paraphrased.
Our long-term goal is therefore to recognize occupations based on their semantic context, for example based on the skills and working activities mentioned in a document.
An important step toward this goal is the ability to measure the similarity between occupations.

The \emph{Federal Institute for Vocational Education and Training (BIBB)} is a central institution for research and development in \gls{VET} in Germany. It identifies future challenges in vocational education, supports innovation, and develops practice-oriented solutions.
The BIBB holds large and diverse datasets related to \gls{VET}. These include both historic data, such as digitized archival documents, and contemporary data, such as social media content or online job advertisements (OJAs).

%% file: parts/introduction/taxonomies.tex

\paragraph{Occupational Taxonomies}~\\
Several standardized taxonomies exist to describe and organize occupations. The \emph{International Standard Classification of Occupations} (ISCO) \citep{ISCO} was developed by the \gls{ILO} and first published in 1958, with the most recent revision in 2008. It provides a common reference for comparing occupational structures across countries. ISCO occupations are organized on skill level.

In Germany, the main reference classification is the \emph{German Classification of Occupations} (\foreignlanguage{ngerman}{Klassifikation der Berufe}, KldB) \citep{KldB2010}, used by the Federal Employment Agency and its research institute. The KldB was first introduced in 1975 and revised several times. In this study, the 2010 version is used.
In contrast to ISCO, the KldB organizes occupations at the level of tasks and activities. The classification is aligned with ISCO, enabling international comparability while preserving national details.
The \emph{German Labor Market Ontology} (GLMO) \citep{Doerpinghaus2023} combines the KldB and the ISCO taxonomy.

\needspace{4\baselineskip}
Both taxonomies follow a hierarchical structure. They specify broader and narrower relations. For example, the ISCO group
\begin{center}
    \emph{611 -- Market Gardeners and Crop Growers}
\end{center}
is more specific than
\begin{center}
    \emph{61 -- Market-oriented Skilled Agricultural Workers}.
\end{center}

However, this hierarchy only provides qualitative relations and does not quantify how similar two occupations actually are. Consequently, it remains unclear how close occupations are to each other when they are located in different branches of the hierarchy or share only partially overlapping tasks.

Our approach is demonstrated for English and German occupational titles, but it can be applied to any language. The embedding model needs to be trained individually for each language in order to properly capture language-specific terminology and semantic relations.

%% file: parts/introduction/contributions.tex

\subsection{Contributions}

The contributions of this paper are:
\begin{itemize}
    \interlinepenalty=10000  
    \item We propose a novel concept for measuring the similarity of occupations that combines both lexical and semantic similarity.
    \item We apply techniques from information retrieval and natural language processing (NLP) to the labor-market domain and demonstrate the proposed similarity measure for occupational titles.
    \item We provide an implementation of the approach and evaluate it on \gls{VET} taxonomy data to assess whether the computed similarity values reflect relations in standard taxonomies.
\end{itemize}

To demonstrate our approach in practice, we provide an online demo\footnote[1]{See \url{https://uni-ko.de/similarity-occupations}.}.
\setcounter{footnote}{1}

%% file: parts/introduction/outline.tex

\subsection{Outline}
The remaining paper is structured as follows:
In \Cref{sec:related_work}, related work on similarity measures and vector representations as well as applications to the VET domain are discussed.
In \Cref{sec:method}, the proposed approach for measuring lexical and semantic similarity is presented.
In \Cref{sec:implementation}, implementation details are described.
In \Cref{sec:evaluation}, the approach is evaluated empirically on standard occupational taxonomies.
Finally, in \Cref{sec:conclusion}, the paper is concluded and directions for future work are outlined.

Additional mathematical background on similarity and distance measures is provided in the appendix.

%% file: parts/related_work.tex

\section{Related Work}
\label{sec:related_work}

Vector embeddings for measuring similarity are a well-established concept in information retrieval and natural language processing.
The novelty of the present work lies in transferring these techniques to the labor-market domain, with a focus on measuring similarity between job titles and ensuring robustness against OCR noise.

The distinction between lexical and semantic similarity is fundamental in text processing research.
Lexical similarity refers to similarity of surface forms, while semantic similarity measures similarity of meaning.
Both concepts are widely used in information retrieval and computational linguistics and form the basis of many matching systems.

\emph{Lexical similarity} is commonly measured using the \emph{Edit Distance} \citep{Levenshtein1966}, also referred to as \emph{Levenshtein Distance}, which counts the minimal number of insertions, deletions, and substitutions required to transform one string into another (see \Cref{sec:lexical_sim}).
Besides the Edit Distance, alternative string-based approaches exist, including Jaccard similarity, q-gram distance, and fuzzy matching techniques.

\emph{Semantic similarity} is typically modeled using vector-space representations of text. In this approach, linguistic units such as words, phrases, or sentences are mapped to numerical vectors in a high-dimensional space. The underlying assumption is that expressions with similar meanings are located close to one another in this space. Similarity between two textual units is therefore commonly measured by computing the distance between their corresponding vectors, for example by using \emph{cosine distance}. Such embeddings as vectors are described in more detail below.

\subsection{Embeddings}

Embeddings can be derived on different levels of granularity. Common for NLP use cases are \emph{word embeddings} and \emph{sentence embeddings}.

\subsubsection{Word Embeddings}
Modern semantic similarity methods rely on distributed word representations, commonly referred to as \emph{word embeddings}. In such representations, each word is encoded as a dense numerical vector.
Prominent approaches include \emph{Word2Vec} \citep{Mikolov2013a}, \emph{GloVe} \citep{Pennington2014}, and \emph{fastText} \citep{Bojanowski2017}.
These models learn vector representations from large corpora in which semantically related words are located close to each other in the embedding space.
In particular, \emph{fastText} incorporates subword information and is therefore well suited for domain-specific terminology and noisy text.

\subsubsection{Sentence Embeddings}
\glsreset{STS}
Beyond word-level representations, \emph{sentence embeddings} enable comparison of longer textual contexts.
\gls{STS} benchmarks \citep{Agirre2012, Cer2017} and models such as Sentence-BERT \citep{Reimers2019} provide embeddings optimized for semantic similarity tasks.

For the embedding of occupations, both word and sentence embeddings are relevant. The primary focus lies on word embeddings; however, occupational labels may consist of multiple words or exhibit a compound structure so that also longer textual units should be represented.

One avenue for future work is to apply sentence-based embeddings to infer occupations from contextual descriptions rather than from explicit job titles.

\subsection{Contextual Neighborhood}
Semantic similarity has already been applied for several use cases.
\citet{Romero2013} applied this idea to text classification by measuring the relatedness between concepts without requiring training data.
They compared classification approaches that rely only on syntactic information to ones that additionally incorporate semantic information. Results show that taking semantic information into account significantly improves classification performance.

Semantic similarity is based on the concept of \emph{contextual neighborhood}: Terms that are \enquote{neighbored}, \ie, that frequently occur in common contexts or are even connected through direct links, are represented as similar in a semantic space.

Embedding models such as \emph{Word2Vec}, \emph{GloVe}, and \emph{fastText} are typically trained on large text corpora, \eg, crawled from Wikipedia. If two expressions frequently occur together, their vectors are likely to point in similar directions. For instance, \enquote{Harry Potter}, \enquote{Hermione Granger}, and \enquote{Ron Weasley} frequently co-occur in Wikipedia articles. As a result, their embeddings are similar in vector space.

This makes embeddings suitable for further quantitative analyses, including the measurement of semantic similarity. At the same time, however, the performance, validity, and interpretability of such similarity measures strongly depend on the quality and characteristics of the underlying embedding model and original data.

\subsection{VET Domain}
In the \gls{VET} domain, in particular for occupations, similarity measures have only been applied in a few publications.

\citet{Schierholz2021} presented an occupation coding system based on various statistical learning algorithms, including regression, nearest-neighbor methods, and tree boosting.
While these approaches typically predict only the top-ranked occupational category, the output values could, in a modified setting that predicts multiple candidate occupations, also be interpreted as similarity scores.

\citet{Simson2023} examined \emph{occupation measurement} in targeted surveys. By asking refined follow-up questions, \eg, whether a position involves management responsibilities, they narrowed down a respondent's occupation.

\citet{Decorte2021} presented JobBERT, a Transformer-based approach, which learns domain-specific embeddings for job titles and skills. This also allows to use these embeddings for similarity estimation between occupations.

\emph{ESCOX} \citep{Kavargyris2025} uses semantic similarity for extracting skills from unstructured text. The tool represents identified skills as vector embeddings and maps them to standardized skills from the ESCO taxonomy using cosine similarity, also making it possible to establish connections to ISCO occupations.

\paragraph{Social Impact}~\\
It is worth highlighting the social impact of occupations. Asking people about their occupation is common practice around the world. \citet[][p.~2]{Schierholz2019} writes:

\begin{quote}
    \enquote{To find out how people live, ask about their occupation. Many answers will be quite informative, revealing more than just the type of work performed.}
\end{quote}

Based on occupational information, sociologists derive various measures, including social status, occupational prestige, and economic position \cfcite{Ganzeboom2003}.
\citet{Safikhani2023} emphasize that occupations are key for measuring inequalities and social exclusion, \eg, through parental occupation determining a specific social status.
An occupation can also have direct financial consequences, influencing insurance premiums or credit decisions \cfcite{Scism2016, Schierholz2021}.

%% file: parts/method.tex

\section{Proposed Method}
\label{sec:method}

We propose a semantic-aware embedding of occupations. The goal is to represent occupation titles as numerical vectors so that semantic similarity is preserved in the vector space. In other words, occupations with similar meaning should remain close to each other after embedding.

Formally, each occupation $o$ is mapped to a vector
\[
\vect{v} = \mathrm{embed}(o) \in \mathbb{R}^d
\]
so that distances in the $d$-dimensional vector space $\mathbb{R}^d$ reflect semantic relations between occupations.

This property is achieved during training of the embedding model. The model learns to arrange the vector space using contrastive learning. Positive pairs consist of occupations with similar meaning, for example (\enquote{software engineer}, \enquote{software developer}), while negative pairs consist of unrelated occupations, for example (\enquote{software engineer}, \enquote{electrician}).
Training pulls vectors of positive pairs closer together and pushes vectors of negative pairs apart. In this way, the model learns a semantic geometry in which meaning corresponds to spatial proximity.

A second important requirement is robustness to noise, especially OCR errors and spelling variations. Classical word embedding methods, such as \emph{Word2Vec}, \emph{GloVe}, and \emph{fastText}, are well suited for short occupation titles. In labor-market research and in taxonomy mapping tasks, \emph{fastText} in particular is frequently used because it can handle subword information and therefore remains stable under small textual distortions.

In later stages, the approach can be extended from isolated occupation titles to full textual context. For this purpose, sentence-based models can be applied in order to infer occupations from contextual skills and activities.

%% file: parts/method/similarity_measures.tex

\subsection{Similarity Measures}
\label{sec:method_similarity_measures}

While lexical similarity can be computed directly from the string representations of two occupations, semantic similarity is calculated on the basis of their vector representations $\vect{v}_{1}$ and $\vect{v}_{2}$.

\subsubsection{Lexical Similarity}
\label{sec:lexical_sim}
As mentioned above, lexical similarity is typically measured using Edit Distance \citep{Levenshtein1966}. Mathematically, Edit Distance can be defined recursively:

Given two strings $x$, $y$:
\[
\begin{aligned}
x &= x_1 x_2 \dots x_m\\
y &= y_1 y_2 \dots y_n
\end{aligned}
\]

Define a matrix
\[
D \in \mathbb{N}^{(m+1)\times(n+1)}
\]
with $D(i,j)=d_{\text{lev}}(x_{1..i},y_{1..j})$.

\bigskip

\paragraph{Initialization:}
\[
\begin{aligned}
D(0,0)&=0\\
D(i,0)&=i \quad \text{(i deletions)}\\
D(0,j)&=j \quad \text{(j insertions)}
\end{aligned}
\]

\paragraph{Recursion:}
\[
D(i,j)=\min
\begin{cases}
    D(i-1,j)+1 & \text{deletion}\\
    D(i,j-1)+1 & \text{insertion}\\
    D(i-1,j-1)+c & \text{match/substitution}
\end{cases}
\]
with
\[
c=
\begin{cases}
    0 & \text{if } x_i=y_j\\
    1 & \text{otherwise}
\end{cases}
\]

\bigskip

Edit Distance is then defined as:
\[
d_{\text{edit}}(x,y)=D(m,n)
\]

This value represents the minimal number of edit operations required to transform one term into the other.

\subsubsection{Semantic Similarity}

Semantic similarity measures the distance of two occupations $o_1$, $o_2$ in meaning rather than in spelling.
To compute it, job titles are embedded into a numerical vector space.
Each occupation $o_i$ is represented by a vector $\vect{v}_i \in \mathbb{R}^d$.
The \emph{semantic similarity} between two occupations is then defined as a function
$$
\simi_{\sem} : \mathcal{O} \times \mathcal{O} \to [0,1],
$$
where \(\mathcal{O}\) denotes the set of occupations. For two occupations
$o_1,o_2 \in \mathcal{O}$, the value
$$
\simi_{\sem}(o_1,o_2) \in [0,1]
$$
quantifies their semantic similarity, with larger values indicating higher similarity.

\paragraph{Cosine Similarity}~\\

In practice, the semantic similarity of two vectors is typically computed using Cosine Similarity:
\[
\simi_{\sem}(o_1,o_2)
=
\frac{\vect{v}_{1}\cdot\vect{v}_{2}}
{\|\vect{v}_{1}\|\;\|\vect{v}_{2}\|}
\]

\pagebreak[2]

\begin{figure}[pt]
    \centering
    \includegraphics[
    width=0.7\textwidth,
    trim=0 0.2cm 0.6cm 0,
    clip
    ]{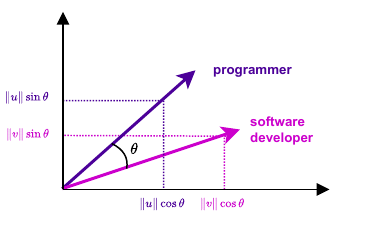}
    \caption{Cosine similarity between two occupation embeddings.}
    \label{fig:cosine_distance}
    \vspace{0.5em plus 1em}
\end{figure}

Cosine similarity focuses on the direction of vectors rather than their magnitude.
The resulting values can be interpreted as follows: a value of $1.0$ indicates that both vectors point in the same direction and therefore represent very similar occupations, a value close to $0.0$ indicates unrelated meanings, and negative values indicate opposite meanings, which rarely occur for occupation embeddings in practice.

Cosine similarity is illustrated in \Cref{fig:cosine_distance}, where the occupations \enquote{software developer} and \enquote{programmer} are represented as vectors and the angle between them determines their cosine similarity.

\subsubsection{Similarity vs. Distance}
In a \emph{similarity function}, a value of $0$ indicates no similarity, whereas a value of
$1$ indicates maximum similarity. For each similarity function, there exists a corresponding distance function which is defined inversely. In a \emph{distance function}, $0$ denotes no distance, that is,
maximum similarity, and $1$ denotes maximum distance.
Further background on the mathematical foundations is provided in the appendix.

%% file: parts/implementation.tex

\section{Implementation}
\label{sec:implementation}

To demonstrate measuring the similarity of occupations in practice, we developed an online demo\footnotemark[1].
The website allows users to enter two occupations; then, the lexical and semantic similarity of these occupations is calculated.

\begin{figure}[tp]
    \centering
    \includegraphics[width=.8\textwidth]{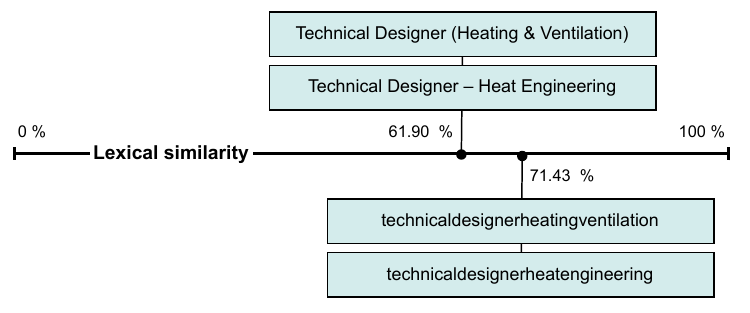}
    \caption{Lexical similarity before and after normalization.}
    \label{fig:normalization}
    \vspace{0.5em plus 0.5em}
\end{figure}

\subsection{Normalization}
Before calculating the lexical similarity between two occupations, the textual representations are normalized in order to eliminate avoidable sources of error. In digitized historical documents, job titles may contain OCR errors; in contemporary data, such as social media content, they may contain spelling errors.
Without normalization, these superficial differences would negatively influence the similarity measure.

The normalization process converts each occupation string into a canonical form by: (i) lowercasing, (ii) unicode normalization, (iii) replacing umlauts and diacritics, (iv) removing special characters, (v) removing punctuation characters, hyphens, and brackets, and (vi) removing spaces. For example:

\begin{center}
    \textit{Data Scientist} $\quad\rightarrow\quad$ \textit{datascientist}.
\end{center}

\pagebreak[3]

\needspace{15\baselineskip}

The normalization procedure is implemented in Python as follows:

\begin{lstlisting}[style=python,caption={Normalization of occupational strings.}]
import re
import unicodedata

def normalize_occupation(s: str) -> str:

  s = s.lower().strip()                    # lowercase
  s = s.translate(_UMLAUT_MAP)             # umlauts
  s = unicodedata.normalize("NFKD", s)     # unicode normalization
  s = "".join(ch for ch in s if not unicodedata.combining(ch))      # diacritics
  s = re.sub(r"[-_/.,;:(){}\[\]]", " ", s) # special characters
  s = re.sub(r"[^a-z0-9]", "", s)          # only alphanumeric
  s = re.sub(r"\s", "", s).strip()         # spaces

  return s
\end{lstlisting}

The normalization step reduces orthographic variations while preserving the core lexical content.
\Cref{fig:normalization} illustrates how this increases the lexical similarity of a pair of occupations, from 61.90\,\% for the original forms to 71.43\,\% for the normalized forms.

\subsection{Dimensionality Reduction and Visualization}

For a meaningful visualization, it is necessary to reduce the high-dimensional occupation vectors to a three-dimensional vector space. This reduction affects only the visualization; all similarity calculations are performed in the original vector space.

There are different methods for dimensionality reduction. All of them transform high-dimensional vectors into a low-dimensional layout, but they differ in how they define a \enquote{good} layout. \emph{\gls{PCA}} \citep{Pearson1901} maximizes the variance and is therefore well suited for preserving the global structure, \ie, relations between clusters; however, information about local neighborhoods can get lost.
In contrast, \emph{t-SNE} \citep{vanderMaaten2008} primarily preserves local neighborhoods but actively distorts the global structure.
\emph{UMAP} \citep{McInnes2018} can be understood as a compromise between these two approaches, as it aims to preserve both local and global structure.

For visualization purposes, the angle between two vectors is particularly important, because cosine similarity measures the similarity of directions rather than absolute positions.

For this reason, UMAP is used to obtain a three-dimensional representation of the first occupational vector. The remaining vectors are then constructed analytically so that the cosine similarity is preserved:

\begin{enumerate}
    \interlinepenalty=10000  
    \item Construct the first vector as an anchor using UMAP.
    \item Construct the second vector analytically so that it has the given cosine similarity to the first vector.
    \item In case of more than two vectors, construct the remaining vectors iteratively so that the cosine distance to all previous vectors is preserved.
\end{enumerate}

The resulting vectors are normalized to the interval $[-1, 1]$, which is the standard range of cosine similarity, where $1$ denotes identical direction, $0$ orthogonality, and $-1$ opposite direction.



%% file: parts/evaluation.tex

\section{Evaluation}
\label{sec:evaluation}

Given two vectors representing occupations, it is generally difficult to determine what the \enquote{correct} similarity value between these occupations should be.
Standard occupational taxonomies provide a useful reference point, since they organize occupations in hierarchical groups, serving as \emph{proxy ground truth data}.

%% file: parts/evaluation/taxonomies.tex

\subsection{Evaluation on Standard Taxonomies}
\label{sec:evaluation_taxonomies}

The international ISCO taxonomy provides a four-level hierarchy of occupations, the German KldB taxonomy a five-level hierarchy.
Intuitively, occupations belonging to the same taxonomic group should also be close to each other in the vector space. Conversely, occupations from different categories should have at least a certain distance.

This enables two kinds of evaluation: comparing lexical with semantic similarity, and assessing how well both measures reflect the classifications of the taxonomies.

\subsubsection{Comparison of Lexical and Semantic Similarity}

\begin{figure}[pt]
    \centering

    \begin{subfigure}{0.9\textwidth}
        \centering
        \includegraphics[width=\textwidth]{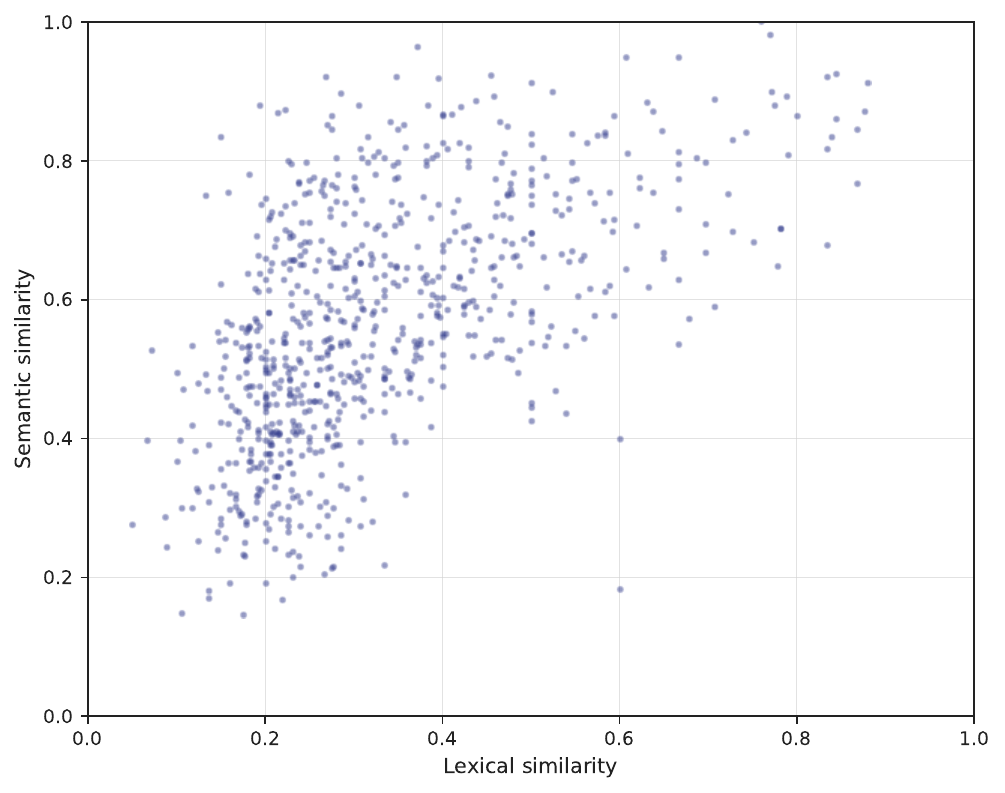}
        \caption{}
        \label{fig:lexical_semantic_scatter}
    \end{subfigure}

    ~\vspace{1em}

    \begin{subfigure}{0.9\textwidth}
        \centering
        \includegraphics[width=\textwidth]{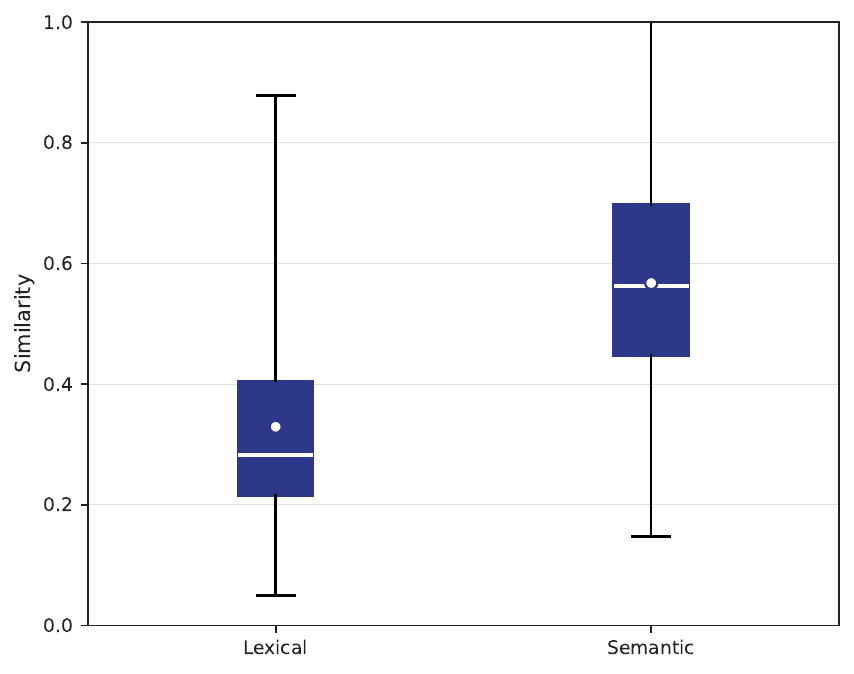}
        \caption{}
        \label{fig:lexical_semantic_box}
    \end{subfigure}

    \caption{Lexical and semantic similarity on ISCO occupations.}
    \label{fig:lexical_semantic}
    \vspace{0.5em plus 0.5em}
\end{figure}

\Cref{fig:lexical_semantic}(a) shows a scatter plot comparing lexical and semantic similarity based on the ISCO taxonomy.
Each pair of ISCO occupations results in one similarity value and is therefore represented by one point in the plot.
All similarity values are normalized to the interval from $0$ (no similarity) to $1$ (maximum similarity).

The lower-right area of the plot, corresponding to a lexical similarity greater than 60\,\% and a semantic similarity less than 50\,\%, is empty.
Occupational terms with a certain lexical similarity are thus also semantically similar: there is no case in which two occupations are lexically similar but semantically dissimilar.

\Cref{fig:lexical_semantic}(b) shows the lexical and semantic similarity values as box plots. The average lexical similarity across all pairs of ISCO occupations is 32.94\,\%, with the central 90\,\% of values ranging from 21.55\,\% to 40.54\,\%.
The average semantic similarity is substantially higher, at 56.76\,\%, with the central 90\,\% of values ranging from 44.78\,\% to 69.77\,\%.
This further illustrates that lexical and semantic similarity capture different forms of closeness.

Regarding lexical similarity, it is also noteworthy that mean and median differ significantly, which indicates high variance within the data and the presence of outliers.

\subsubsection{Comparison to a Taxonomy}

\begin{table}[t]
    \centering
    \begin{tabularx}{\textwidth}{Xrrr}
        \toprule
        \textbf{Level} & \textbf{\# Pairs} & \textbf{Median} & \textbf{Mean} \\
        \midrule
        \begin{filecontents*}{data/hierarchy.csv}
level;num;mean;medi
\textbf{\ordinal{1}{st}}: Occupational area;       8\,082\,602; \textbf{75.14\,\%}; 71.42\,\%
\textbf{\ordinal{2}{nd}}: Occupational main group; 1\,200\,971; \textbf{73.99\,\%}; 67.44\,\%
\textbf{\ordinal{3}{rd}}: Occupational group;         416\,043; \textbf{76.91\,\%}; 83.38\,\%
\textbf{\ordinal{4}{th}}: Occupational sub-group;      75\,525; \textbf{78.93\,\%}; 88.54\,\%
\textbf{\ordinal{5}{th}}: Occupational type;          103\,408; \textbf{78.94\,\%}; 87.94\,\%
\end{filecontents*}
\csvreader[
        head to column names,
        separator=semicolon,
        late after line=\\
        ]{data/hierarchy.csv}
        {}
        {\level & \num & \medi & \mean}
        \bottomrule
    \end{tabularx}
    \caption{Semantic similarity on different levels of the KldB taxonomy.}
    \label{tab:kldb_hierarchy}
    \vspace{0.5em plus 0.5em}
\end{table}

\Cref{tab:kldb_hierarchy} reports the mean and median similarity for each hierarchy level of the German KldB taxonomy.
For each level, occupation pairs are assigned to disjoint sets according to the exact number of shared leading digits in their KldB codes.
For example, the \ordinal{3}{rd} level contains pairs that share the first three digits but differ in the fourth digit, whereas the \ordinal{5}{th} level contains pairs with identical five-digit codes.
The semantic similarity values reported in this table are computed using the \emph{fastText} approach.
The number of pairs is lower than the number of all possible combinations because for some unusual job titles no embedding could be calculated.

The mean values generally increase with the hierarchy level, though not strictly monotonically.
The \ordinal{2}{nd} level of the KldB taxonomy constitutes an interesting exception: occupation pairs sharing the first two digits are not more similar than pairs sharing only the first digit.
The mean values for the \ordinal{4}{th} and \ordinal{5}{th} level are almost identical, while the median value for the \ordinal{5}{th} level even decreases. This indicates that the \ordinal{5}{th} KldB level adds only limited additional semantic information beyond the \ordinal{4}{th} level.

Several authors have reported difficulties in distinguishing occupations particularly at the \ordinal{5}{th} level of the KldB taxonomy \cfcite{Doerpinghaus2025c, Reiser2025, Dorau2025b, Esser2026b}. The results presented here quantitatively confirm these observations.

One promising direction for future work is to use semantic similarity to measure the \enquote{density} of occupational taxonomies. Such an approach could help identify which occupational areas are densely covered by occupations and where there are gaps within the classification system.

\paragraph{Kruskal-Wallis Statistical Test}~\\
Since the occupation pairs are assigned to five disjoint groups according to the KldB hierarchy levels, differences in semantic similarity between these groups can be assessed using the \emph{Kruskal-Wallis Test}.
This test evaluates whether the groups originate from the same distribution or not.
The Kruskal-Wallis Test indicates statistically significant differences ($p<0.001$) between the distributions on different hierarchy levels. However, the estimated effect size is very small ($\varepsilon^2=0.0015$). This suggests that the hierarchy level alone explains only a negligible proportion of the variability in semantic similarity.

%% file: parts/evaluation/embeddings.tex

\subsection{Embedding Approaches}
\label{sec:evaluation_embeddings}

For calculating the occupation embeddings, three different methods were compared:
\emph{fastText}, \emph{GloVe}, and \emph{Word2Vec}.

\begin{figure}[t]
    \centering
    \includegraphics[width=.9\textwidth]{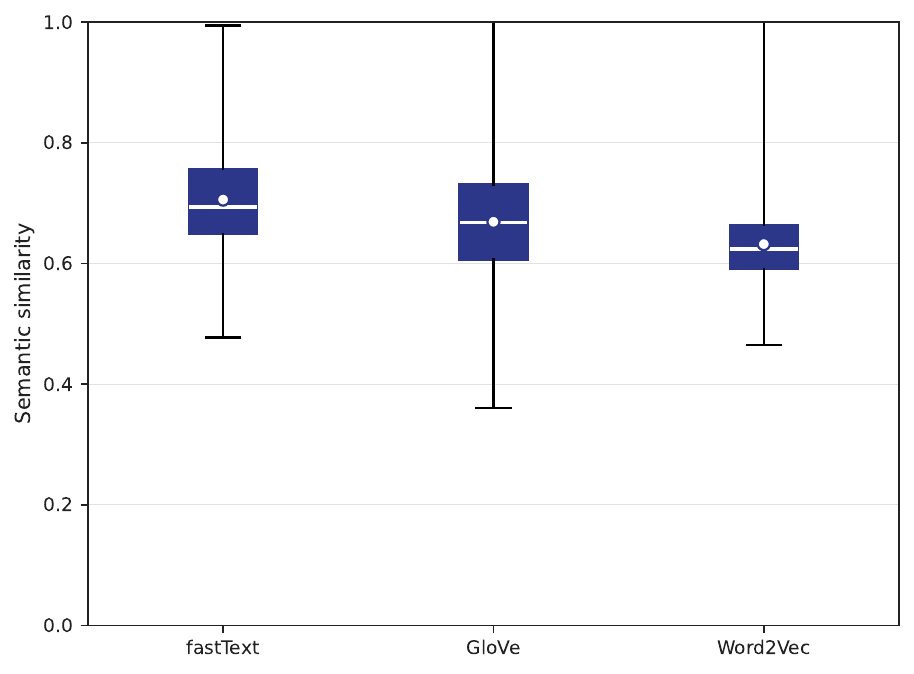}
    \caption{Comparison of different embedding approaches.}
    \label{fig:embedding_approaches_boxplot}
    \vspace{0em plus 0.5em}
\end{figure}

\Cref{fig:embedding_approaches_boxplot} shows the distribution of semantic similarity values for three embedding approaches, based on ISCO occupation titles.
Minimum, mean, median, and maximum values are displayed. The boxes represent the central 50\,\% interval.

The results show that the three embedding approaches lead to different similarity distributions.
\emph{fastText} tends to produce higher similarity values than the other approaches, with a mean similarity of 70.59\,\%.
While \emph{Word2Vec} has the narrowest central 50\,\% interval $[59.06\,\%, 66.34\,\%]$, indicating that most similarity values are concentrated in a small range, \emph{GloVe} has the widest interval $[60.66\,\%, 73.07\,\%]$.

The number of embeddable occupation pairs is identical for all three approaches, since they all use a very similar vocabulary and identical Python helper functions, \eg, for tokenization.
Out of 94\,830 occupation pairs, 94\,395 could be embedded (99.54\,\%).
This confirms that differences between the approaches are not caused by vocabulary coverage, but rather by the different vector representations produced by the three embedding methods.

%% file: parts/evaluation/gender.tex

\subsection{Gender-Specific Forms}
\label{sec:evaluation_gender}

A particular characteristic of the German language is that many job titles exist in both a male and a female form, for example \enquote{Koch} and \enquote{Köchin} (\emph{cook}).
In English, such gender-specific variants are less common, with only a few examples like \enquote{actor} and \enquote{actress}.
These parallel female and male forms in German language provide a useful test case for evaluating semantic embeddings.
A detailed discussion of gender-specific German job titles and associated bias effects is provided by \citet{Kostadinovska2025}.

\begin{figure}[t]
    \centering
    \includegraphics[width=0.9\textwidth]{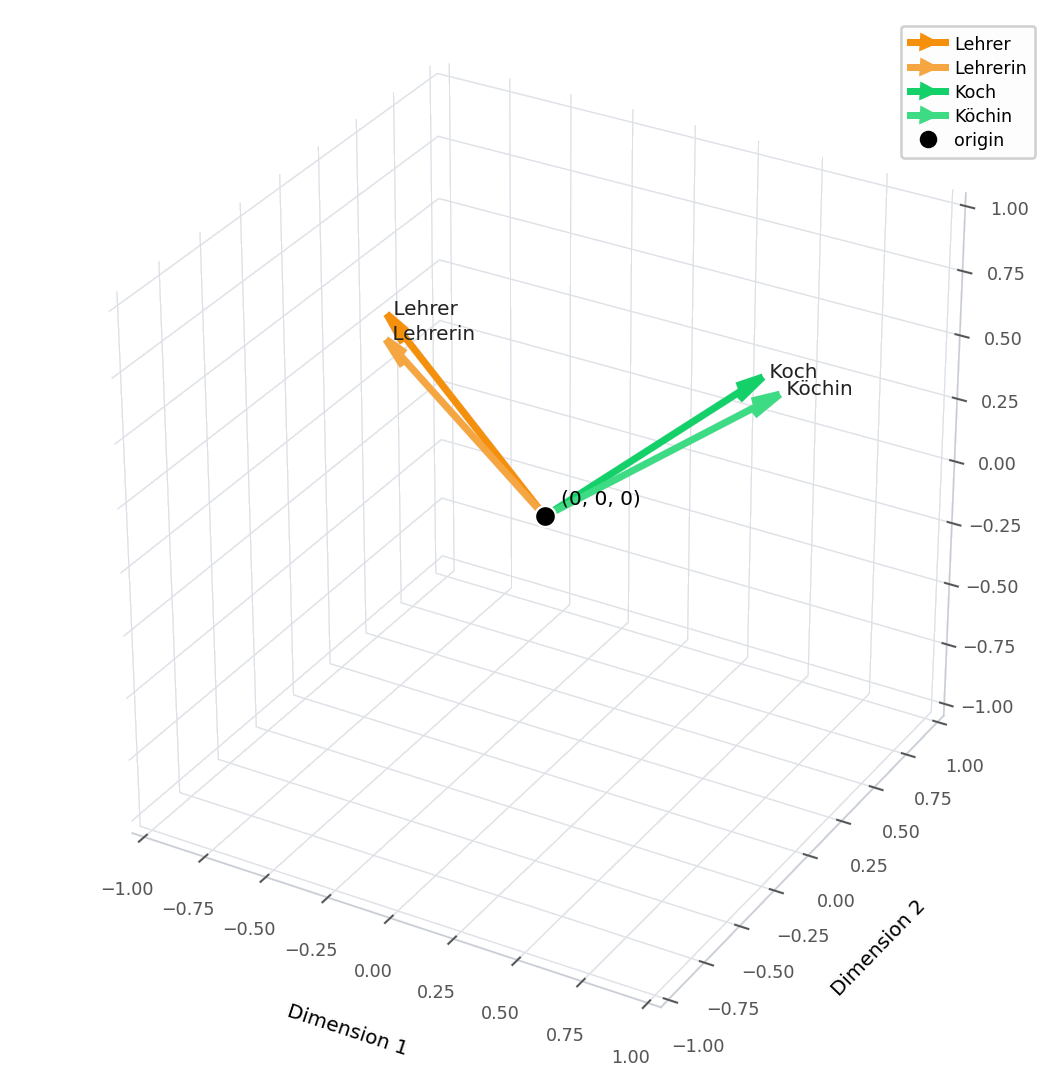}
    \caption{Vectors for example German male and female job titles.}
    \label{fig:male_female}
    \vspace{0em plus 0.5em}
\end{figure}

Since female and male forms refer to the identical occupation, their numerical embedding, \ie, the direction of the corresponding vectors, should also be nearly identical.

\begin{table}[t]
    \centering
    \begin{tabularx}{0.7\textwidth}{Xr}
        \toprule
        \begin{filecontents*}{data/gender.csv}
meas;val
Minimum;35.10\,\%
Mean;99.63\,\%
Median;100.00\,\%
Maximum;100.00\,\%
\end{filecontents*}
\csvreader[
        head to column names,
        separator=semicolon,
        late after line=\\
        ]{data/gender.csv}
        {}
        {\textbf{\meas} & \val}
        \bottomrule
    \end{tabularx}
    \caption{Semantic similarity of gender-specific job titles (pairs of female and male forms referring to the identical occupation).}
    \label{tab:gender}
    \vspace{0em plus 0.5em}
\end{table}

\Cref{fig:male_female} shows example vectors for female and male job titles.
\Cref{tab:gender} reports the minimum, mean, median, and maximum similarity between female and male forms referring to the same occupation. Both the mean similarity (99.63\,\%) and the median similarity (100.00\,\%) are high, indicating that the embedding model correctly treats the gender-specific forms as semantically almost identical. Only a small number of outliers show noticeably lower similarity. The minimum similarity of 35.10\,\% is observed for the occupation of \enquote{Weihnachtsmann}~/ \enquote{Weihnachtsfrau} (\emph{Santa Claus}); presumably because the female form is unusual.

\pagebreak[2]

%% file: parts/conclusion.tex

\section{Conclusion}
\label{sec:conclusion}

This paper introduced a concept for measuring the similarity of occupations by combining lexical and semantic similarity. While lexical similarity measures the similarity of textual data at the string level, semantic similarity compares occupations based on their meaning using vector representations. Together, these complementary measures provide a comprehensive basis for comparing occupations.

\pagebreak[1]

Experiments on standard taxonomies demonstrated that lexical and semantic similarity capture different aspects of occupational relatedness. The evaluation showed that semantic similarity generally reflects the hierarchical structure of occupational taxonomies, providing evidence that standard embedding approaches capture meaningful semantic relations between occupations; at the same time, however, it also revealed some anomalies in the German KldB taxonomy.

%% file: parts/conclusion/future_work.tex

\subsection{Future Work}
\label{sec:conclusion_future_work}

One key objective of future work is to extend the similarity analysis from isolated occupation titles to full sentences and textual context. In particular, Semantic Textual Similarity (STS; cf. \cite{Agirre2012, Cer2017}) methods, such as \emph{Sentence-BERT} (SBERT; \cite{Reimers2019}), will be investigated. This allows embeddings to incorporate contextual information like mentioned skills and working activities, rather than relying only on the explicit job title. In line with our long-term research agenda, the objective is to recognize occupations even when they are only described implicitly in text.
By modeling contextual meaning instead of explicit forms, occupation recognition also becomes more robust to spelling variations and OCR errors.
As a particularly challenging edge case for future work, \citet{Spoladore2026} pointed out that occupations may even have different meanings depending on the industry or department. For instance, the occupation of a \enquote{data analyst} differs depending on whether the position is located in an IT department or a finance department.

Another promising avenue for future work is to re-train embedding models using occupational taxonomy data. In the current approach, general standard embeddings, particularly \emph{fastText}, were used. Re-training a state-of-the-art embedding method specifically on occupational data could improve the representation of occupations in the vector space. Such domain-specific embeddings may better capture distances between occupations while reducing \enquote{noise}, \ie, by excluding terms that are not relevant to the occupational domain from re-training.

\pagebreak[1]
\needspace{2\baselineskip}

Overall, this work establishes a theoretically grounded and practically applicable basis for measuring occupational similarity. As part of our long-term research agenda, the proposed similarity measures constitute an important step toward the semantic interpretation, extraction, and classification of occupations. Beyond VET research, the approach may support a wide range of labor-market applications and can also be transferred to other domains.

%% file: parts/method/mathematical_foundations.tex

\subsection{Mathematical Background}
\label{sec:method_mathematical}

Let $X$ be an arbitrary set whose elements (\eg, occupations) are to be compared.
For each similarity function
$$
\simi : X \times X \rightarrow [0,1],
$$
where $0$ denotes no similarity and $1$ denotes maximal similarity, a corresponding distance function
\[
\begin{aligned}
    &d : X \times X \rightarrow \mathbb{R}_{\ge 0} \\
    &d(x,y) = 1-\simi(x,y)
\end{aligned}
\]
can be defined. Conversely, for this distance measure, $0$ indicates no distance, while larger values indicate greater distance.

Ideally, this distance function should satisfy the mathematical properties of a metric. A function
\[
d : X \times X \rightarrow \mathbb{R}_{\ge 0}
\]
is called a metric on a set $X$ if for all $x,y,z \in X$ the following properties hold:

\begin{enumerate}
    \item Non-negativity:
    \[
    d(x,y)\ge 0
    \]

    \item Definiteness:
    \[
    d(x,y)=0 \iff x=y
    \]

    \item Symmetry:
    \[
    d(x,y)=d(y,x)
    \]

    \item Triangle inequality:
    \[
    d(x,z)\le d(x,y)+d(y,z)
    \]
\end{enumerate}

\subsubsection{Lexical Similarity}
For lexical similarity, the absolute Edit Distance $d_{\edit}(x,y)$ satisfies all metric properties and therefore forms a proper metric space. However, in practical applications the distance is often normalized by the string length, for example
\[
\frac{d_{\edit}(x,y)}{\max(|x|,|y|)}.
\]
This normalization improves interpretability but violates the triangle inequality. Consequently, the normalized edit distance is no longer a true metric.

\subsubsection{Semantic Similarity}
For semantic similarity, occupations are embedded as vectors $\vect{v_1},\vect{v_2} \in \mathbb{R}^d$.
In practice, cosine similarity is commonly used:
\[
\simi_{\sem}(x,y)=
\cos(\vect{v_1},\vect{v_2})=
\frac{\vect{v_1}\cdot\vect{v_2}}{\|\vect{v_1}\|\;\|\vect{v_2}\|}.
\]

Cosine similarity does not define a metric. The identity property is violated, since
\[
\cos(\vect{v_1},\vect{v_2})=1 \;\not\Rightarrow\; x=y,
\]
meaning that similar but not equal occupations $\vect{v_1},\vect{v_2}$ may obtain $\cos(\vect{v_1},\vect{v_2})=1$ and thus $d(x,y)=1-\cos(\vect{v_1},\vect{v_2}) = 0$.
Furthermore, the triangle inequality does not generally hold for cosine distance.

In contrast, the Euclidean distance
\[
d_{\text{euclid}}(x,y)=\|\vect{v_1}-\vect{v_2}\|_2
\]
would satisfy all metric properties. Nevertheless, cosine-based similarity remains the practical standard in embedding-based semantic similarity because it better captures angular relations in high-dimensional vector spaces.